\ifdefined\pdfoutput\pdfoutput=1\fi 
\documentclass[citations=numeric]{arXiv/researchreport}
\usepackage{xspace}

\usepackage{cuted} 

\usepackage{currfile} 

\usepackage{caption} 

\newif\ifshowcomments
\showcommentstrue 

\ifshowcomments

\newcommand{\TODO}[1]{\textbf{\color{red}[TODO: #1]}}

\DeclareRobustCommand{\issue}[2][Issue]{{\color{blue}\textbf{[#1:}~#2\textbf{]}}}

\else

\newcommand{\TODO}[1]{}
\DeclareRobustCommand{\issue}[2][]{}

\fi

\newcommand{\up}{\ensuremath{\uparrow}}
\newcommand{\dn}{\ensuremath{\downarrow}}

\usepackage{colortbl}
\usepackage{tikz}
\usetikzlibrary{arrows.meta,positioning}
\definecolor{stainNucleus}{RGB}{40,90,200}
\definecolor{stainTubulin}{RGB}{205,55,55}
\definecolor{stainER}{RGB}{225,170,25}
\definecolor{stainTarget}{RGB}{45,150,75}

\colorlet{HeadingColor}{black}

\makeatletter
\expandafter\let\expandafter\rr@tabstar\csname tabular*\endcsname
\expandafter\let\expandafter\rr@endtabstar\csname endtabular*\endcsname
\def\rr@textwidth{\textwidth}
\@namedef{tabular*}#1{%
  \def\rr@tabwidth{#1}%
  \ifx\rr@tabwidth\rr@textwidth
    \let\rr@tabend\rr@endtabstar
    \def\rr@tabnext{\rr@tabstar{#1}}%
  \else
    \let\rr@tabend\endtabular
    \setlength{\tabcolsep}{6pt}%
    \let\rr@tabnext\tabular
  \fi
  \rr@tabnext}
\@namedef{endtabular*}{\rr@tabend}
\makeatother

\makeatletter
\DeclareRobustCommand{\onedot}{%
  \futurelet\@let@token\@onedot
}
\def\@onedot{%
  \ifx\@let@token.\else.\null\fi\xspace
}
\makeatother

\def\ie{\emph{i.e}\onedot} 
 
 \def\vs{\emph{vs}\onedot}

\def\etal{\emph{et al}\onedot}
\renewcommand{\etal}{\textit{et al.}\xspace}

\hypersetup{
  colorlinks=true,
  citecolor=HeadingColor,
  linkcolor=HeadingColor,
  urlcolor=HeadingColor
}

\title{\LARGE The Inactivity Shortcut: Improving Physics Rewards and Metrics in Inference-Time Scaling for Video Generation}

\author[1,*]{Hebao Zhu}
\author[2,3,4,*]{Lyu Xun}
\author[3,4]{Pu Ren}
\author[1,\ensuremath{\dagger}]{Dongxia Wu}

\affil[1]{Mohamed bin Zayed University of Artificial Intelligence}
\affil[2]{School of Information, Renmin University of China}
\affil[3]{Zhongguancun Academy}
\affil[4]{Zhongguancun Institute of AI}

\equalcontribution
\correspondingauthor{
  Dongxia Wu (\href{mailto:dongxia.wu@mbzuai.ac.ae}{dongxia.wu@mbzuai.ac.ae})
}

\date{December 2026}
\hypersetup{pdfauthor={Hebao Zhu, Lyu Xun, Pu Ren, Dongxia Wu}}

\newif\ifcvprversion
\cvprversionfalse       

\begin{document}
\maketitle
\markboth{The Inactivity Shortcut}{The Inactivity Shortcut}

\begin{abstract}
Best-of-$N$ selection with a physical-plausibility reward is a common inference-time scaling strategy for video generation: a pretrained generator samples candidate videos, and a reward model keeps the most plausible one. We show that this pipeline is vulnerable to an \textbf{inactivity shortcut}: videos with less motion can score higher without being more physically plausible, a bias that affects both the reward that selects videos and the metric that evaluates them. First, PhysicsIQ's spatiotemporal IoU gives full credit when both generated and reference frames lack detected motion, explaining most of the score increase under WMReward selection in our diagnostic experiment.
We introduce \textbf{PhysicsIQ$^\star$}, which removes this credit, updates reference normalization, and agrees more closely with blinded human judgments. Second, WMReward, based on V-JEPA~2 prediction error, favors blurred estimates and completed videos with less detected motion. We propose the \textbf{Motion-Texture Reward (MTR)}, a training-free rule that screens candidates for motion and texture before ranking them with WMReward. The inference-time scaling experiment results show MTR achieves the highest PhysicsIQ$^\star$ scores compared with the baseline methods for three tested generators. We further demonstrate its generalizability through direct transfer from PhysicsIQ to VideoPhy without hyperparameter retuning, improving semantic adherence over WMReward on two text-to-video generators.
These findings motivate joint audits of selection rewards and evaluation metrics when assessing physical improvements.
\end{abstract}


\section{Introduction}
\label{sec:intro}

\begin{figure*}[t]
\centering
\includegraphics[width=0.99\textwidth]{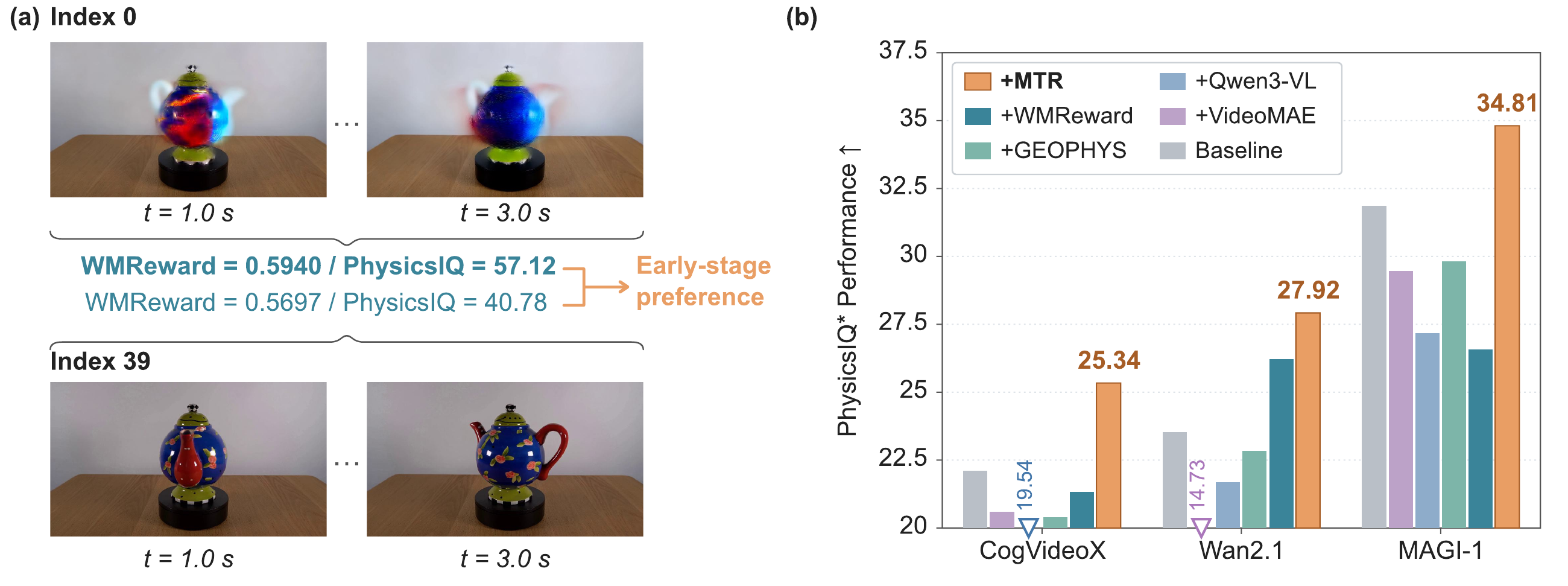}
\vspace{-10pt}
\caption{
    \textbf{Diagnosing the inactivity shortcut and improving video selection.}
    (a) Both WMReward and the original PhysicsIQ assign higher scores to the blurred early estimate (index 0) than to the sharper final output (index 39) from the same denoising trajectory. Frames are shown at $t=1.0$\,s and $3.0$\,s.
    (b) Our motion- and texture-based selection method, MTR, achieves the highest PhysicsIQ$^\star$ scores among the evaluated methods across three generators, using $N=16$ candidates per input; Baseline denotes an average over all candidates (uniform selection). PhysicsIQ$^\star$ removes credit for jointly empty motion masks from the ST-IoU component.
}
\label{fig:teapot}
\vspace{-12pt}
\end{figure*}

Video generative models~\cite{wan2025wan,yang2025cogvideox,teng2025magi} produce visually compelling videos but often lack \emph{physical plausibility}: consistency between depicted dynamics and real-world physics.
Objects may vanish, pass through one another, or behave implausibly under gravity~\cite{bansal2024videophy,bansal2025videophy2,meng2024phygenbench,motamed2025physicsiq,kang2024worldmodel}, limiting their reliability as predictions of future physical events.

Training can improve physical plausibility through reward-gradient fine-tuning~\cite{prabhudesai2024vader} or alignment with video foundation model representations~\cite{zhang2025videorepa}, but retraining large models is costly.
\emph{Inference-time scaling} offers a complementary route, spending extra test-time computation on a frozen generator~\cite{ma2025inferencescaling,singhal2025fksteering,he2025evosearch}.
Its simplest form, \emph{best-of-$N$ (BoN) selection}, samples $N$ videos for one input and uses a reward model to select the highest-scoring candidate.
BoN assumes that a pretrained generator can produce plausible videos but does so inconsistently~\cite{yuan2026wmreward}; its success therefore requires rewards that rank physical plausibility and metrics that measure actual improvement.

Latent world models offer such rewards.
V-JEPA~2~\cite{assran2025vjepa2,bardes2024revisiting} predicts future-frame representations from past frames, and V-JEPA prediction error increases for videos that violate intuitive physics~\cite{garrido2025intuitive}.
WMReward~\cite{yuan2026wmreward} treats lower prediction error as greater plausibility.
With BoN, it reports substantial gains on PhysicsIQ~\cite{motamed2025physicsiq}, which compares generated continuations with recordings of physical experiments through motion location and timing.

We show that both scores are susceptible to an \emph{inactivity shortcut}: less detected motion can raise scores without greater physical plausibility.
Along a single denoising trajectory (\cref{fig:teapot}(a)), the first clean-video estimate averages possible futures and is blurred and nearly static; the final estimate commits to a sharp outcome and becomes the generated video.
A physical-plausibility score should prefer this final video over an early estimate with no well-defined physical event, yet both PhysicsIQ and WMReward prefer the latter.
The mechanisms differ: \emph{metric bias} arises because PhysicsIQ's spatiotemporal IoU gives full credit when neither generated nor reference frames contain detected motion; \emph{reward bias} arises because WMReward interprets low prediction error as plausibility, although reduced detail or motion can also lower it.
These biases can reinforce each other: WMReward selects lower-motion videos, and gains over random selection largely reflect agreement on inactivity (\cref{sec:diagnosis}).

\begin{figure*}[t!]
  \centering
  \scalebox{1}{\includegraphics[width=\textwidth]{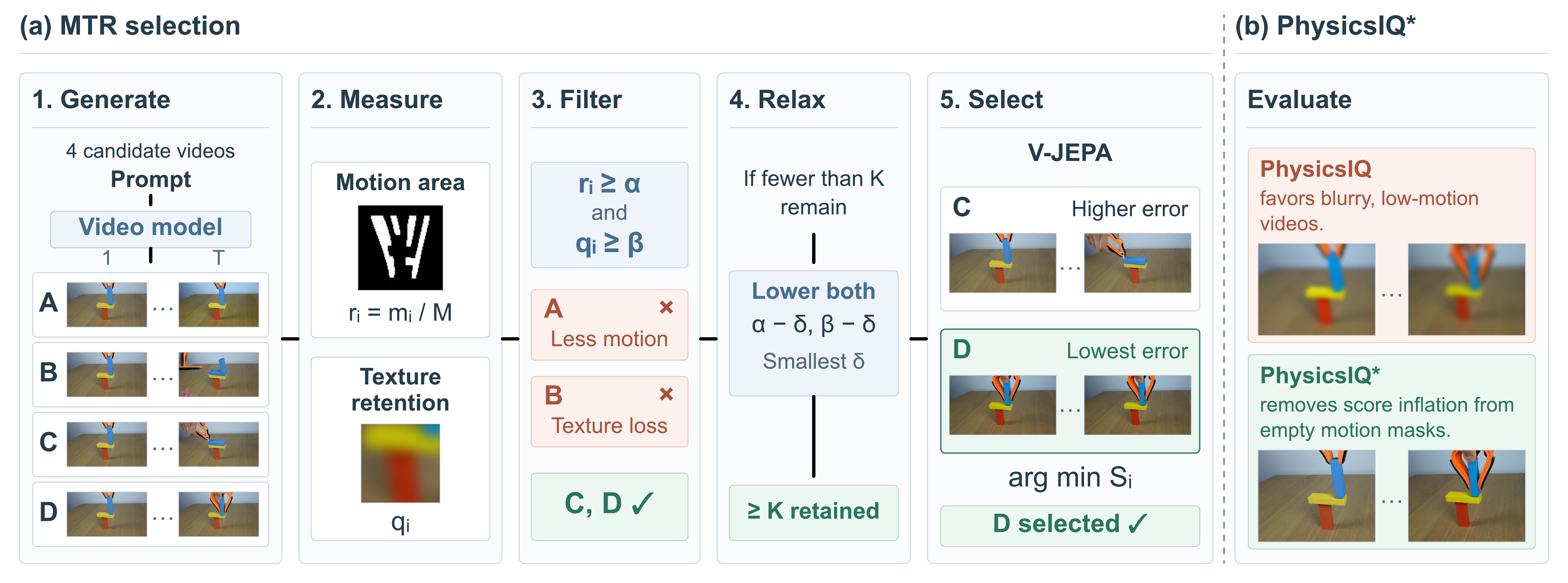}}
  \vspace{-12pt}
    \caption{\textbf{Overview of MTR selection and PhysicsIQ$^\star$ evaluation.}
    (a) MTR screens candidates for sufficient motion and texture retention before ranking them with WMReward. Candidates A and B fail the motion and texture criteria, respectively. If fewer than $K$ candidates pass, both thresholds are relaxed until at least $K$ qualify. Among the eligible candidates, D is selected for its lowest V-JEPA~2 prediction error.
    (b) PhysicsIQ$^\star$ removes credit for jointly empty motion masks from ST IoU and recomputes the reference normalization. The examples illustrate how this modification reduces the preference for blurred, low-motion videos arising from agreement on inactivity.} 
  \label{fig:main-method}
  \vspace{-12pt}
\end{figure*}

We address both biases at their source (\cref{fig:main-method}).
For evaluation, \textbf{PhysicsIQ$^\star$} assigns zero rather than full credit to frames with no detected motion in either video and recomputes normalization against real recordings, leaving other components unchanged.
Independently of selection, it agrees more often than the original score with blind human judgments on randomly sampled candidate pairs.

For selection, \textbf{Motion-Texture Reward (MTR)} screens out candidates with substantially less motion than others in the pool or substantial texture loss relative to the input, then ranks the remaining candidates with WMReward.
This training-free rule preserves the world model's predictive signal while preventing it from favoring inactive candidates, without additional V-JEPA~2 forward passes.

We evaluate two image-to-video and one video-to-video generator on PhysicsIQ, and two text-to-video generators on VideoPhy~\cite{bansal2024videophy}.
MTR achieves the highest PhysicsIQ$^\star$ among evaluated rewards for all three PhysicsIQ generators and is the only method to outperform uniform selection for each.
Thresholds selected on held-out PhysicsIQ inputs transfer unchanged to VideoPhy, improving semantic adherence over WMReward for both text-to-video generators; human raters prefer MTR's selections to WMReward's in all five settings.
As pools grow from 4 to 16 candidates, WMReward's PhysicsIQ$^\star$ declines, indicating reward over-optimization~\cite{gao2023scaling}, whereas MTR scores highest with the largest pools.
Our contributions are threefold:
\begin{itemize}[leftmargin=*,topsep=3pt,itemsep=3pt,parsep=0pt]
\item \textit{Diagnosing the inactivity shortcut.} We identify distinct biases in PhysicsIQ and WMReward that can reinforce each other, allowing benchmark gains without evidence of greater physical plausibility.

\item \textit{Modifying evaluation with PhysicsIQ$^\star$.} Our minimal revision removes credit for frames with no detected motion in either video and recomputes reference normalization, improving agreement with blind human judgments on randomly sampled candidate pairs.

\item \textit{Training-free selection with MTR.} MTR combines motion and texture screening with WMReward ranking. It achieves the highest PhysicsIQ$^\star$ among evaluated rewards, transfers to VideoPhy without retuning, and benefits from larger pools where WMReward fails to improve.
\end{itemize}

\section{Related Work}
\label{sec:related}

\noindent\textbf{Inference-time scaling for diffusion models.}
Inference-time scaling uses extra test-time computation to steer pretrained generators.
Ma~\etal~\cite{ma2025inferencescaling} frame it as initial-noise search with separate verifier and search choices.
FK steering~\cite{singhal2025fksteering} resamples intermediate particles using reward potentials; SVDD~\cite{li2024svdd} selects transitions via soft values; EvoSearch~\cite{he2025evosearch} uses selection and mutation; and LatSearch~\cite{zhao2026latsearch} learns timestep-conditioned rewards for resampling and pruning without repeated video decoding.
VideoReward~\cite{liu2025videoreward} learns visual-quality, motion-quality, and alignment rewards from human preferences, while PhyT2V~\cite{xue2025phyt2v} refines prompts through iterative LLM-guided physical reasoning.
Proxy over-optimization can degrade the true objective~\cite{gao2023scaling}; we demonstrate this for a physics reward and show how metric bias conceals it.

\noindent\textbf{Physical plausibility in video models.}
VideoMAE~\cite{tong2022videomae} reconstructs masked pixels, while V-JEPA~\cite{bardes2024revisiting,assran2025vjepa2} predicts masked or future features.
V-JEPA prediction error distinguishes possible from impossible events~\cite{garrido2025intuitive}; Joseph~\etal~\cite{joseph2026interpreting} locate the strongest physical information at intermediate layers, in a subspace largely distinct from motion direction.
VADER~\cite{prabhudesai2024vader} fine-tunes generators with reward gradients, including V-JEPA temporal consistency; VideoREPA~\cite{zhang2025videorepa} transfers physical knowledge through token-relation alignment; and JEDi~\cite{luo2025beyond} compares generated and real distributions in V-JEPA feature space.
At inference time, WMReward~\cite{yuan2026wmreward} uses V-JEPA~2 prediction error for selection and gradient guidance, while GEOPHYS~\cite{interno2026geophys} ranks videos by feature-trajectory geometry under frozen image encoders.
We identify the preference of prediction-error rewards for blurred or low-motion videos.

\noindent\textbf{Evaluating physical video generation.}
VBench~\cite{huang2024vbench,zheng2025vbench2} evaluates quality, consistency, and prompt adherence, adding dynamic degree because static videos can score well on consistency.
VideoPhy~\cite{bansal2024videophy} assesses semantic adherence and physical commonsense in material interactions; VideoPhy-2~\cite{bansal2025videophy2} adds diverse actions and violated-rule annotations.
PhyGenBench~\cite{meng2024phygenbench} evaluates physical phenomena, temporal order, and naturalness using law-based prompts.
IntPhys~2~\cite{bordes20252} and LikePhys~\cite{yuan2025likephys} probe physical violations with matched possible and impossible videos.
PhysicsIQ~\cite{motamed2025physicsiq} compares generated continuations with real experiments using motion-mask overlaps and pixel MSE, normalized by agreement between repeated real recordings.
PhysicsIQ Verified~\cite{radsch2026verified} refines prompts and ground truth and adopts per-sample scoring, but keeps the per-frame spatiotemporal IoU rule and thus the empty-mask credit identified here.
We use PhysicsIQ to evaluate agreement with real physical outcomes and VideoPhy to test selection-rule transfer to text-to-video generation.

\section{Preliminaries}
\label{sec:preliminaries}

\noindent\textbf{Inference-time selection.}
The conditioning input $c$ comprises text paired with an observed image for image-to-video (I2V), a video clip for video-to-video (V2V), or text alone for text-to-video (T2V) generation.
Sampling with $N$ independent noise seeds yields a candidate pool $\mathcal P=\{v_i\}_{i=1}^{N}$.
Given a scalar reward $R$, best-of-$N$ (BoN) selects
\begin{equation}
  i^\star=\arg\max_{i\in\{1,\dots,N\}}R(v_i).
  \label{eq:bon}
\end{equation}
BoN leaves the generator unchanged and costs linearly in $N$.
All selection methods use identical pools, isolating the effect of the selection rule.
\emph{Uniform selection} denotes expected performance under random selection from the pool.

\noindent\textbf{PhysicsIQ.}
PhysicsIQ~\cite{motamed2025physicsiq} measures agreement between generated continuations and real physical outcomes.
Each input includes a scene description, a conditioning observation, and two real recordings from separate takes of the same experiment.
The generated video and second recording are each compared with the first; the real-real comparison quantifies natural variability.
Let $G_t,R_t\in\{0,1\}^{H\times W}$ be binary motion masks marking changed pixels at frame $t$ in the generated and real videos, with $I_t=|G_t\cap R_t|$ and $U_t=|G_t\cup R_t|$.
Spatiotemporal IoU (ST IoU) measures motion location and timing via average per-frame overlap:
\begin{equation}
  q_t=
  \begin{cases}
    I_t/U_t, & U_t>0,\\
    1, & U_t=0,
  \end{cases}
  \qquad
  \mathrm{ST}=\frac{1}{T}\sum_{t=1}^{T}q_t.
  \label{eq:original-st}
\end{equation}
Spatial IoU (SP) measures motion location using temporally aggregated masks; weighted spatial IoU (WS) measures motion location and amount; and mean squared error (MSE) measures pixel agreement~\cite{motamed2025physicsiq}.

Let $a_n^k$ and $b_n^k$ denote generated-real and real-real values of component $k\in\{\mathrm{ST},\mathrm{SP},\mathrm{WS},\mathrm{MSE}\}$ for input $n$.
PhysicsIQ averages components over the evaluation set $\mathcal V$,
\begin{equation}
  \bar a^k=\frac{1}{|\mathcal V|}\sum_{n\in\mathcal V}a_n^k,
  \qquad
  \bar b^k=\frac{1}{|\mathcal V|}\sum_{n\in\mathcal V}b_n^k,
  \label{eq:dataset-means}
\end{equation}
then normalizes the IoUs by real-real agreement and subtracts excess MSE:
\begin{equation}
  \mathrm{IQ}=100\operatorname{clip}_{[0,1]}\Bigl(\frac{1}{3}\sum_{k\in\mathcal K}\frac{\bar a^k}{\bar b^k}-\bar a^{\mathrm{MSE}}+\bar b^{\mathrm{MSE}}\Bigr),
  \label{eq:original-composite}
\end{equation}
where $\mathcal K=\{\mathrm{ST},\mathrm{SP},\mathrm{WS}\}$.
We use IQ to represent the PhysicsIQ score. 100 corresponds to agreement between the two real recordings.

\noindent\textbf{World-model reward.}
WMReward~\cite{yuan2026wmreward} scores predictability under V-JEPA~2~\cite{assran2025vjepa2}, which encodes context frames and predicts subsequent-frame representations.
Averaging cosine errors between these predictions and the candidate's own encoded frames over sliding windows yields $S(v)$ and reward $R_{\mathrm{WM}}(v)=1-S(v)$.
BoN thus selects the candidate with the most predictable future, without using a real reference video.

\section{Method}
\label{sec:method}


We address the two biases with a revised evaluation metric and a constrained candidate selection rule, illustrated in~\cref{fig:main-method}. The details are presented as follows. 


\subsection{\texorpdfstring{PhysicsIQ$^\star$}{PhysicsIQ*}}
\label{sec:metric-correction}

\noindent\textbf{Empty masks in ST IoU.}
In~\cref{eq:original-st}, a frame in which neither video contains motion ($U_t=0$) receives the maximum score $q_t=1$. 
Let $p_{00}=T^{-1}\sum_t\mathbf 1[U_t=0]$ denote the fraction of such frames.
Separating them from the frames with motion gives
\begin{equation}
  \mathrm{ST}=p_{00}+\frac{1}{T}\sum_{t:\,U_t>0}\frac{I_t}{U_t}.
  \label{eq:decomposition}
\end{equation}
The first term does not measure whether the generated motion matches the real motion; it only counts frames in which both videos are still. A candidate can raise ST by moving less: in every frame in which the real scene is still, a static candidate receives full credit, whereas a candidate with any detected motion, plausible or not, receives none. Blurred candidates benefit similarly, because blurring weakens the intensity changes from which motion masks are computed. The first term rewards inactivity, and \cref{sec:diagnosis} shows that it dominates the ST gains of reward-based selection.

\noindent\textbf{Modified ST IoU.}
We assign zero instead of one to frames with two empty masks:
\begin{equation}
  q_t^\star=\frac{I_t}{\max(U_t,1)},
  \qquad
  \mathrm{ST}^\star=\frac{1}{T}\sum_{t=1}^{T}q_t^\star.
  \label{eq:corrected-st}
\end{equation}
Since $I_t=0$ whenever $U_t=0$, the correction removes exactly the first term of \cref{eq:decomposition}:
\begin{equation}
  \mathrm{ST}^\star=\mathrm{ST}-p_{00}.
  \label{eq:identity}
\end{equation}
We keep $T$ in the denominator, rather than averaging only over frames with motion, so that all candidates of an input are scored over the same time interval.
Frames in which neither video moves therefore contribute nothing to $\mathrm{ST}^\star$.
Spurious motion in frames where the real scene is still continues to receive zero, as in the original score, and it also lowers the spatial components whenever it occurs at locations where the real scene does not move.

\noindent\textbf{\texorpdfstring{PhysicsIQ$^\star$}{PhysicsIQ*} score.}
PhysicsIQ$^\star$, denoted by $\mathrm{IQ}^\star$, uses
\cref{eq:original-composite} with ST replaced by $\mathrm{ST}^\star$ for both generated videos and real-reference pairs.
We recompute the corresponding normalizer $\bar b^{\mathrm{ST}^\star}$, preserving the interpretation of 100 as agreement between real recordings; all other components and the aggregation remain unchanged.
We keep the dataset-level normalization of \cref{eq:dataset-means} rather than per-sample normalization~\cite{radsch2026verified}: for inputs whose two real recordings share little or no motion, the per-sample denominator $b_n^{\mathrm{ST}^\star}$ is close to zero, and the per-sample ratio becomes ill-conditioned, but the dataset means remain well-defined, and every input stays in the evaluation set. 
Since the correction follows from the definition of ST IoU alone, it is independent of any reward/selection method; a blind human study (supplementary~\cref{sec:human-protocol}) validates it.

\subsection{Motion-Texture Reward}
\label{sec:method-two}

\noindent\textbf{Why prediction-error rewards favor inactivity.}
WMReward measures predictability, which differs from physical plausibility.
A video whose content changes little, or whose details are blurred away, leaves little to predict and therefore incurs a low prediction error, even if its dynamics are implausible.
Larger candidate pools are more likely to contain such videos, so the bias can grow with the selection budget.
\Cref{sec:diagnosis} confirms that WMReward prefers blurred estimates and selects videos with substantially less motion than uniform selection.
Instead of replacing the world model, MTR restricts its comparison to candidates that retain motion and texture, the two properties that the shortcut sacrifices. For a pool $\mathcal P=\{v_i\}_{i=1}^{N}$, let $S_i=S(v_i)$ denote the WMReward prediction error of candidate $v_i$.

\noindent\textbf{Motion screening.}
For each candidate, we compute binary activity masks $A_{i,t}\in\{0,1\}^{H\times W}$ on $F$ sampled frames by comparing each frame with a running estimate of the background. 
The motion area of candidate $i$ and its value relative to the pool are
\begin{equation}
\begin{aligned}
  m_i&=\frac{1}{FHW}\sum_{t,u,v}A_{i,t}(u,v),\\
  M&=\operatorname{median}\{m_j:m_j>0\},\\
  r_i&=\frac{m_i}{\max(M,\epsilon)},
\end{aligned}
  \label{eq:relative-motion}
\end{equation}
where $\epsilon$ is a small constant for numerical stability; we set $M=1$ if no candidate has positive motion area.
A candidate passes the motion screen if $r_i\geq\alpha$, \ie, if it keeps at least a fraction $\alpha$ of the median motion area in its pool.
Normalizing by the pool median adapts the screen to the amount of motion that is typical for each input, and the screen does not prefer larger motion once the threshold is met.

\noindent\textbf{Texture screening.}
Blur can remove details while leaving some motion, so we additionally compare each candidate's texture with that of a reference frame \(x_0\). For I2V, \(x_0\) is the conditioning image; for V2V, it is the last frame of the conditioning clip; for T2V, it is the first frame of the generated candidate itself. We divide $x_0$ and sampled frames into corresponding patches, and let $E_{0,p}$ and $E_{i,t,p}$ denote the mean squared Laplacian response in patch $p$ of $x_0$ and of frame $t$ of candidate $i$, respectively. The remaining texture is
\begin{equation}
  q_i=\frac{1}{F}\sum_{t=1}^{F}
  \frac{\sum_p\min(E_{i,t,p},E_{0,p})}
       {\max(\sum_p E_{0,p},\epsilon)}.
  \label{eq:texture-retention}
\end{equation}
Capping each patch at its reference energy prevents excess sharpness in one region from compensating for texture loss elsewhere. A candidate passes the texture screen if $q_i\geq\beta$.

\noindent\textbf{Selection.}
To leave enough alternatives for WMReward, we relax both thresholds when fewer than $K$ candidates pass both screens.
Let $k=\min(K,N)$, and define the deficit of each candidate and the eligible set as
\begin{equation}
\begin{aligned}
  d_i&=\max(\alpha-r_i,\,\beta-q_i),\\
  \delta&=\max(0,d_{(k)}),\qquad
  \mathcal A=\{i:d_i\leq\delta\},
\end{aligned}
  \label{eq:screening-relaxation}
\end{equation}
where $d_{(k)}$ is the $k$-th smallest deficit.
A candidate passes both screens if and only if $d_i\leq0$.
If at least $k$ candidates pass, then $\delta=0$ and $\mathcal A$ contains exactly the passing candidates; otherwise, both thresholds are lowered by the smallest common amount $\delta$ that keeps at least $k$ candidates, including ties at the boundary.
MTR then selects the eligible candidate with the highest WMReward,
\begin{equation}
  i^\star=\arg\min_{i\in\mathcal A}S_i.
  \label{eq:screened-selection}
\end{equation}
Motion and texture determine eligibility, while the world model determines the final choice.
The screens rely on inexpensive image statistics, and candidates outside $\mathcal A$ need not be scored by V-JEPA~2, so MTR requires no additional world-model forward passes (supplementary \cref{sec:reward-time}).
We specify $\alpha$, $\beta$, and $K$ in \cref{sec:exp-setup} and evaluate each component in \cref{tab:components}.

\section{Experiments}
\label{sec:experiments}

\begin{figure*}[t]
  \centering
  \scalebox{1}[0.99]{\includegraphics[width=\textwidth]{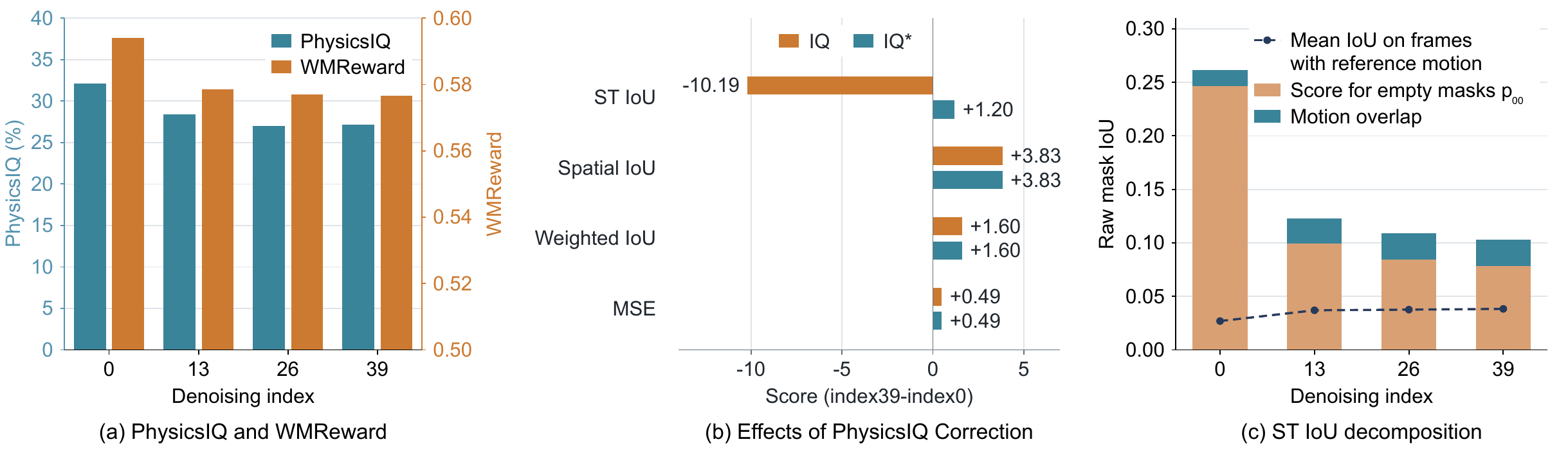}}
  \vspace{-17pt}
  \caption{\textbf{PhysicsIQ and WMReward favor index 0.}
  (a) Mean PhysicsIQ (blue, left axis) and WMReward (orange, right axis). Both scores are highest at index 0.
  (b) Component contributions to the score difference (index 39 minus index 0) under IQ (orange) and IQ$^\star$ (blue). Positive values favor index 39; only the ST IoU contribution changes with the correction.
  (c) Raw ST IoU decomposed into the empty-mask term $p_{00}$ and the motion-overlap term, both averaged over $T=80$ frames; the dashed line shows the mean IoU over frames with reference motion.
  Empty masks account for 94.24\% of ST IoU at index 0.}
  \label{fig:metric}
  \vspace{-12pt}
\end{figure*}

\subsection{Experimental Setup}
\label{sec:exp-setup}

\noindent\textbf{Benchmarks and generators.}
PhysicsIQ~\cite{motamed2025physicsiq} contains 198 inputs from 66 physical scenarios recorded from three viewpoints.
We tune MTR thresholds on 30 randomly sampled inputs and report the main selection results on the remaining 168, recomputing normalization, baselines, and maxima on this evaluation set.
For I2V, Wan2.1-14B~\cite{wan2025wan} and CogVideoX-5B-I2V~\cite{yang2025cogvideox} receive scene descriptions and observed frames; for V2V, MAGI-1-4.5B~\cite{teng2025magi} receives scene descriptions and 3-second clips. Unless otherwise stated, each model generates $N=16$ candidate continuations per input, each lasting 5 seconds.
For T2V transfer, we use VideoPhy's~\cite{bansal2024videophy} 344 test prompts covering solid-solid, solid-fluid, and fluid-fluid interactions, sampling $N=8$ candidates per prompt with Wan2.1-14B-T2V~\cite{wan2025wan} and MAGI-1-4.5B-T2V~\cite{teng2025magi}.
Generation settings appear in supplementary \cref{sec:generation-settings}.

\noindent\textbf{Baselines.}
We compare MTR with four rewards on identical candidate pools.
VideoMAE~\cite{tong2022videomae} minimizes masked reconstruction error averaged over four fixed masks on 16 uniformly sampled frames.
Qwen3-VL~\cite{bai2025qwen3vl} uses 32 uniformly sampled frames to rank candidates by its answer logit to a binary physical-plausibility question.
GEOPHYS~\cite{interno2026geophys} ranks candidates by feature-trajectory geometry under frozen image encoders.
WMReward~\cite{yuan2026wmreward} and MTR use V-JEPA~2 ViT-giant~\cite{assran2025vjepa2}.
We run all methods, including WMReward, on our pools. Different pools and generation settings yield different scores from those in~\cite{yuan2026wmreward}.

\noindent\textbf{Evaluation metrics.}
On PhysicsIQ, we report spatial IoU, ST IoU$^\star$, weighted spatial IoU, MSE, original IQ, and corrected IQ$^\star$ (\cref{sec:preliminaries,sec:metric-correction}), with original ST IoU in supplementary \cref{sec:original-st-iou}.
We report the \emph{fraction of maximum gain} (FMG): the improvement over uniform selection relative to the maximum achievable within the candidate pools,
\begin{equation}
  \mathrm{FMG}_{Q}=\frac{Q_{\mathrm{sel}}-Q_{\mathrm{base}}}{Q_{\max}-Q_{\mathrm{base}}},
  \qquad Q\in\{\mathrm{IQ},\mathrm{IQ}^\star\},
  \label{eq:future-maximum-gain}
\end{equation}
where $Q_{\mathrm{sel}}$ scores selected videos and $Q_{\mathrm{base}}$ scores uniform selection by averaging raw components over all candidates per input.
$Q_{\max}$ uses each input's candidate with the largest contribution to the dataset-level score, computed separately for IQ and IQ$^\star$ (supplementary \cref{sec:physicsiq-maxima}). On VideoPhy, semantic adherence (SA) is the mean probability assigned by the official VideoCon-Physics evaluator~\cite{bansal2024videophy}. We omit the video-only physical commonsense (PC) score, which can favor videos showing less of the prompted interaction.

\noindent\textbf{Implementation details.}
We extract motion masks following PhysicsIQ~\cite{motamed2025physicsiq}, with threshold 10 for generated videos, and evaluate $T=80$ frames at 16 FPS per video.
MTR uses $K=N/2$ and thresholds $\alpha=0.24$ and $\beta=0.58$, selected by grid search on the 30 held-out PhysicsIQ inputs (supplementary \cref{sec:threshold-selection}).
These thresholds are shared across generators and transferred unchanged to VideoPhy.

\subsection{Diagnosing the Inactivity Shortcut}
\label{sec:diagnosis}

\noindent\textbf{Probe along a denoising trajectory.}
For each PhysicsIQ input, we probe both scores on clean-video estimates (the denoiser's predictions of the final video) saved at indices 0, 13, 26, and 39 of a 40-step Wan2.1 trajectory.
At index 0, the estimate comes from nearly pure noise; under its squared-error objective, the denoiser approximates the posterior mean over plausible videos~\cite{karras2022edm}, averaging out motion and detail.
Later estimates commit to a specific outcome, with index 39 essentially the final video.
A physical-plausibility score should therefore prefer index 39; favoring the implausible, blurred index 0 instead rewards absent detail and motion over plausible dynamics.

\noindent\textbf{PhysicsIQ prefers the blurred estimate.}
PhysicsIQ peaks at index 0 in \cref{fig:metric}(a).
The decomposition in \cref{fig:metric}(b) shows that spatial IoU, weighted spatial IoU, and MSE favor index 39, but the ST IoU contribution to IQ favors index 0 by 10.19 points and outweighs these gains.
\Cref{fig:metric}(c) traces this advantage to empty masks: the term $p_{00}$ defined in \cref{eq:decomposition} accounts for 94.24\% of ST IoU at index 0.
Mean ST IoU falls from 0.2617 at index 0 to 0.1028 at index 39, even as the motion-overlap term increases.
After correction, the ST IoU$^\star$ contribution to IQ$^\star$ favors index 39 by 1.20 points, and IQ$^\star$ ranks it above index 0, consistent with the unchanged components.

\noindent\textbf{WMReward prefers the blurred estimate.}
WMReward ranks index 0 highest among the four estimates for 141 of 198 inputs, or 71.2\%.
Its mean decreases from index 0 to 39, as shown in \cref{fig:metric}(a).
In the example in \cref{fig:teapot}(a), the blurred estimate at index 0 receives a higher reward than the sharp estimate at index 39.



\noindent\textbf{The two biases compound in BoN selection.}
Compared with uniform selection from four completed videos per input, WMReward reduces detected motion area from 3.76\% to 1.82\% (a 51.6\% reduction), with reductions for 93\% of inputs.
ST IoU nevertheless rises from 0.08886 to 0.13934; the empty-mask term $p_{00}$ accounts for 98.5\% of this gain, while the motion-overlap term barely changes (0.02041 to 0.02118).
The original metric thus credits the reward's preference for inactivity as improved temporal agreement.

\begin{table*}[t]
  \centering
  \caption{\textbf{Generation performance on PhysicsIQ.}
  BoN with $N=16$ on the 168 evaluation inputs.
  Model rows average all candidates (uniform selection), and IQ$^\star$ uses the corrected ST IoU.
  IQ$_{\mathrm{FMG}}$ and IQ$_{\mathrm{FMG}}^\star$ report the fraction of the maximum available gain recovered for IQ and IQ$^\star$, using the mean baseline and the maxima recomputed on these inputs.
  Original ST IoU and maximum values are reported in Appendix~\ref{sec:additional-physicsiq}.
  Best and second best values for each model are bold and underlined, respectively.}
  \label{tab:physicsiq-comparison}
  \footnotesize
  \setlength{\tabcolsep}{3pt}
  \begin{tabular*}{\textwidth}{@{\extracolsep{\fill}}l*{8}{c}@{}}
    \toprule
    Model and selection
    & \shortstack{Spatial IoU\up}
    & \shortstack{ST IoU$^\star$\up}
    & \shortstack{Weighted IoU\up}
    & MSE\dn
    & \shortstack{IQ (\%)\up}
    & \shortstack{IQ$^\star$ (\%)\up}
    & \shortstack{IQ$_{\mathrm{FMG}}$ (\%)\up}
    & \shortstack{IQ$_{\mathrm{FMG}}^\star$ (\%)\up} \\
    \midrule
    \multicolumn{9}{c}{\textit{I2V Generation}} \\
    \midrule
    \textit{Wan2.1-14B} & 0.2613 & \underline{0.0276} & 0.1504 & 0.01510 & 27.03 & 23.54 & 0.00 & 0.00 \\
    \quad + VideoMAE & 0.1789 & 0.0253 & 0.0974 & 0.02923 & 17.23 & 14.73 & -40.29 & -42.65 \\
    \quad + Qwen3-VL & 0.2450 & 0.0231 & 0.1438 & 0.01662 & 26.37 & 21.68 & -2.74 & -9.01 \\
    \quad + GEOPHYS & 0.2506 & 0.0203 & 0.1582 & 0.01274 & 30.74 & 22.84 & 15.24 & -3.40 \\
    \quad + WMReward & \underline{0.2777} & 0.0239 & \underline{0.1786} & \textbf{0.00830} & \underline{34.29} & \underline{26.23} & \underline{29.83} & \underline{13.01} \\
    \quad + MTR & \textbf{0.2934} & \textbf{0.0283} & \textbf{0.1869} & \underline{0.00912} & \textbf{34.60} & \textbf{27.92} & \textbf{31.09} & \textbf{21.20} \\
    \midrule
    \textit{CogVideoX-5B} & \underline{0.2265} & 0.0281 & 0.1239 & 0.00834 & 27.55 & \underline{22.10} & 0.00 & \underline{0.00} \\
    \quad + VideoMAE & 0.2136 & \textbf{0.0306} & 0.1095 & 0.01091 & 23.59 & 20.60 & -19.20 & -9.05 \\
    \quad + Qwen3-VL & 0.2010 & 0.0223 & 0.1146 & 0.00796 & 27.87 & 19.54 & 1.55 & -15.45 \\
    \quad + GEOPHYS & 0.2094 & 0.0228 & 0.1210 & 0.00809 & 32.00 & 20.41 & 21.61 & -10.19 \\
    \quad + WMReward & 0.2134 & 0.0246 & \underline{0.1281} & \underline{0.00748} & \underline{32.06} & 21.33 & \underline{21.91} & -4.66 \\
    \quad + MTR & \textbf{0.2522} & \underline{0.0304} & \textbf{0.1494} & \textbf{0.00746} & \textbf{34.38} & \textbf{25.34} & \textbf{33.18} & \textbf{19.57} \\
    \midrule
    \multicolumn{9}{c}{\textit{V2V Generation}} \\
    \midrule
    \textit{MAGI-1-4.5B} & \underline{0.2879} & \textbf{0.0494} & \underline{0.1871} & 0.00647 & 40.94 & \underline{31.86} & 0.00 & \underline{0.00} \\
    \quad + VideoMAE & 0.2708 & \underline{0.0489} & 0.1670 & 0.00864 & 36.08 & 29.46 & -24.49 & -12.88 \\
    \quad + Qwen3-VL & 0.2487 & 0.0388 & 0.1641 & 0.00614 & 39.55 & 27.17 & -7.01 & -25.19 \\
    \quad + GEOPHYS & 0.2689 & 0.0405 & 0.1868 & \underline{0.00600} & \underline{43.91} & 29.82 & \underline{14.96} & -10.97 \\
    \quad + WMReward & 0.2406 & 0.0356 & 0.1668 & \textbf{0.00567} & 41.39 & 26.57 & 2.28 & -28.44 \\
    \quad + MTR & \textbf{0.3171} & 0.0472 & \textbf{0.2139} & \textbf{0.00567} & \textbf{47.83} & \textbf{34.81} & \textbf{34.69} & \textbf{15.88} \\
    \bottomrule
  \end{tabular*}
\end{table*}

\subsection{Results and Analysis}
\label{sec:results}

\noindent\textbf{Performance on PhysicsIQ.}
\cref{tab:physicsiq-comparison} compares all rewards on the 168 PhysicsIQ inputs with $N=16$. MTR achieves the highest IQ and IQ$^\star$ for all three generators.
In terms of IQ$^\star_{\mathrm{FMG}}$, MTR recovers 21.20\%, 19.57\%, and 15.88\% of the maximum available gain on Wan2.1, CogVideoX, and MAGI-1, respectively, exceeding WMReward by 8.19, 24.23, and 44.32 percentage points. It is the only method that improves on uniform selection under IQ$^\star$ for all three generators; every other reward has a negative IQ$^\star_{\mathrm{FMG}}$ for at least two of them.
The improvements hold for both I2V and V2V generation.
The component columns of \cref{tab:physicsiq-comparison} show that MTR improves spatial IoU, ST IoU$^\star$, and weighted spatial IoU over WMReward for all three generators, while its MSE is higher for Wan2.1 and nearly identical for CogVideoX and MAGI-1. Since spatial and weighted spatial IoU are unaffected by our metric correction, these gains show that the advantage of MTR does not stem from the corrected component alone.

The shortcut is not specific to WMReward. For every generator, the gap between IQ$_{\mathrm{FMG}}$ and IQ$^\star_{\mathrm{FMG}}$ is the largest for GEOPHYS and WMReward. For all three generators, both methods raise the original ST IoU well above the baseline (supplementary \cref{tab:original-st-iou}) while leaving ST IoU$^\star$ unchanged or lower, \ie, their gains in temporal agreement come from empty masks.

\begin{table}[!t]
  \centering
  \caption{\textbf{Semantic adherence on VideoPhy.}
  SA (\%) is the mean VideoCon-Physics probability for each interaction type and over all test prompts, using BoN with $N=8$; model rows average all eight candidates.
  MTR uses the thresholds selected on PhysicsIQ without retuning.
  Best and second best values for each model are bold and underlined, respectively.}
  \label{tab:VideoPhy}
  \setlength{\tabcolsep}{3pt}
  \footnotesize
  \begin{tabular*}{\linewidth}{@{\extracolsep{\fill}} l *{4}{c} @{}}
    \toprule
    Reward & Solid / Solid & Solid / Fluid & Fluid / Fluid & Overall \\
    \midrule
    \textit{Wan2.1-14B (T2V)} & 32.53 & 52.77 & 37.89 & 41.98 \\
    +\ GEOPHYS & \underline{38.59} & \underline{58.58} & 42.19 & \underline{47.65} \\
    +\ WMReward & 36.00 & 55.34 & \underline{49.91} & 46.43 \\
    +\ MTR & \textbf{40.93} & \textbf{59.32} & \textbf{52.64} & \textbf{50.61} \\
    \midrule
    \textit{MAGI-1-4.5B (T2V)} & 15.34 & 43.52 & 27.13 & 29.19 \\
    +\ GEOPHYS & \underline{24.05} & 47.26 & \underline{36.54} & \underline{35.90} \\
    +\ WMReward & 20.47 & \underline{49.34} & 31.77 & 34.53 \\
    +\ MTR & \textbf{27.30} & \textbf{53.13} & \textbf{37.45} & \textbf{39.89} \\
    \bottomrule
  \end{tabular*}
\end{table}

\noindent\textbf{Generalization to VideoPhy.}
\cref{tab:VideoPhy} compares MTR with GEOPHYS and WMReward on VideoPhy, reporting SA for each interaction type and across all test prompts.
MTR uses the thresholds selected on PhysicsIQ without retuning.
It attains the highest SA in every interaction category and overall for both generators.
Its overall SA exceeds that of WMReward by 4.18 points on Wan2.1 and 5.36 points on MAGI-1, and that of uniform selection by 8.63 and 10.70 points, respectively.
Human raters, who judge physical plausibility directly, also prefer MTR over WMReward on VideoPhy (supplementary \cref{sec:human-protocol}).

\begin{table}[b]
  \centering
  \caption{\textbf{Effect of the number of candidates.}
  IQ$^\star$ (\%) on the 168 PhysicsIQ evaluation inputs and SA (\%) on all 344 VideoPhy prompts, using the first $N$ candidates of each pool in generation order; VideoPhy pools contain eight candidates.
  MTR uses $K=N/2$.
  Bold marks the better result at each $N$.}
  \label{tab:Ablation}
  \footnotesize
  \setlength{\tabcolsep}{3pt}
  \begin{tabular*}{\columnwidth}{@{\extracolsep{\fill}}llccc@{}}
    \toprule
    Model & Reward & $N=4$ & $8$ & $16$ \\
    \midrule
    \multicolumn{5}{c}{PhysicsIQ: IQ$^\star$ (\%)} \\
    \midrule
    MAGI-1-4.5B (V2V) & WMReward & 27.65 & 26.72 & 26.57 \\
    & MTR & \textbf{30.92} & \textbf{31.96} & \textbf{34.81} \\
    \addlinespace[2pt]
    Wan2.1-14B (I2V) & WMReward & 26.88 & 26.61 & 26.23 \\
    & MTR & \textbf{27.24} & \textbf{27.56} & \textbf{27.92} \\
    \addlinespace[2pt]
    CogVideoX-5B (I2V) & WMReward & 21.72 & 21.73 & 21.33 \\
    & MTR & \textbf{22.96} & \textbf{23.17} & \textbf{25.34} \\
    \midrule
    \multicolumn{5}{c}{VideoPhy: SA (\%)} \\
    \midrule
    Wan2.1-14B (T2V) & WMReward & \textbf{49.98} & 46.43 & --- \\
    & MTR & 48.50 & \textbf{50.61} & --- \\
    \addlinespace[2pt]
    MAGI-1-4.5B (T2V) & WMReward & 35.92 & 34.53 & --- \\
    & MTR & \textbf{38.48} & \textbf{39.89} & --- \\
    \bottomrule
  \end{tabular*}
\end{table}

\noindent\textbf{Effect of the Number of Candidates.}
\cref{tab:Ablation} varies the pool size $N$, using the first $N$ candidates of each pool. On PhysicsIQ, the IQ$^\star$ of WMReward is lower at $N=16$ than at $N=4$ for all three generators, consistent with larger pools being more likely to contain low-motion candidates that the reward selects. This is a signature of reward over-optimization~\cite{gao2023scaling}: additional inference-time computation yields worse selections under IQ$^\star$. In contrast, the IQ$^\star$ of MTR increases with $N$ and exceeds that of WMReward at every $N$ for all three generators, with the largest margin at $N=16$. On VideoPhy, the SA of MTR increases from $N=4$ to $N=8$ for both generators and exceeds that of WMReward at $N=8$. Screening allows selection to benefit from larger pools instead of being misled by them.

\begin{figure*}[t]
  \centering
  \includegraphics[width=\textwidth]{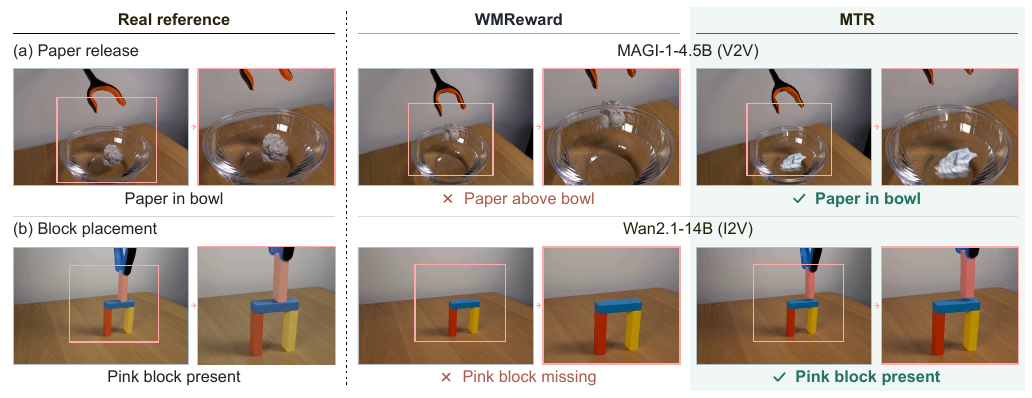}
  \vspace{-14pt}
  \caption{\textbf{Videos selected by MTR and WMReward.}
  The columns show the real reference, WMReward selections, and MTR selections.
  The top row shows paper release with MAGI-1 (V2V), and the bottom row
  shows block placement with Wan2.1 (I2V).
  In the WMReward selections, the paper remains above the bowl and
  the pink block disappears.
  In the MTR selections, the paper reaches the bowl and the pink block
  remains visible, consistent with the reference.}
  \vspace{-12pt}
  \label{fig:selection-examples}
\end{figure*}

\begin{table}[t]
  \centering
  \caption{\textbf{Ablation of MTR on PhysicsIQ.}
  IQ$^\star$ (\%) on the 168 evaluation inputs with $N=16$.
  Check marks enable the motion screen ($\alpha$), the texture screen ($\beta$), and the relaxation to $K=8$ candidates.
  Without $K$, the thresholds are strict, and WMReward selects from the full pool if no candidate passes.
  Best values for each model are bold.}
  \vspace{-10pt}
  \label{tab:components}
  \footnotesize
  \setlength{\tabcolsep}{2pt}
  \begin{tabular*}{\columnwidth}{@{\extracolsep{\fill}}ccc*{3}{c}@{}}
    \toprule
    $\alpha$ & $\beta$ & $K$ & \shortstack{Wan2.1\\14B} & \shortstack{CogVideoX\\5B} & \shortstack{MAGI-1\\4.5B} \\
    \midrule
    $\checkmark$ & -- & -- & 23.70 & 23.46 & 25.16 \\
    -- & $\checkmark$ & -- & 26.48 & 22.09 & 26.70 \\
    $\checkmark$ & -- & $\checkmark$ & 26.31 & 24.80 & 31.43 \\
    -- & $\checkmark$ & $\checkmark$ & 26.55 & 23.87 & 29.72 \\
    $\checkmark$ & $\checkmark$ & $\checkmark$ & \textbf{27.92} & \textbf{25.34} & \textbf{34.81} \\
    \bottomrule
  \end{tabular*}
  \vspace{-12pt}
\end{table}

\noindent\textbf{Component Ablation.}
\label{sec:ablation}
\cref{tab:components}~evaluates the components of MTR on PhysicsIQ with $N=16$.
Without relaxation, the thresholds are applied strictly, and the strict motion screen falls below WMReward on Wan2.1 and MAGI-1.
Relaxation, which keeps at least $K$ candidates for WMReward to rank, lets either screen alone improve on WMReward for all three generators.
Combining the motion and texture screens with relaxation gives the highest IQ$^\star$ for every generator, exceeding the better single screen by 1.37, 0.54, and 3.38 points on Wan2.1, CogVideoX, and MAGI-1, respectively, so the two screens are complementary.
The thresholds themselves are selected on held-out inputs (supplementary \cref{sec:threshold-selection}).

\noindent\textbf{Qualitative Results.}
\cref{fig:selection-examples} compares videos selected by MTR and WMReward for I2V and V2V generation on PhysicsIQ. For WMReward selections, the paper remains above the bowl, and the pink block disappears. For MTR selections, the paper reaches the bowl, and the block remains visible. Additional examples on VideoPhy are provided in the supplementary material (\cref{fig:selection-videophy}). In a blind human study (\cref{sec:human-protocol}), IQ$^\star$ agrees with human preferences more often than IQ for all three generators, and raters prefer the selections of MTR over those of WMReward in all five settings.

\section{Conclusion}
\label{sec:conclusion}



We identify an \emph{inactivity shortcut} in physics-guided inference-time scaling for video generation. PhysicsIQ rewards agreement on inactivity, while WMReward can favor blurred candidates with little detected motion. Together, these biases can make reduced observable dynamics appear as improved physical plausibility.
We address these biases with a modified evaluation metric, PhysicsIQ$^\star$, and a training-free selection rule, MTR. PhysicsIQ$^\star$ removes credit for jointly empty motion masks and agrees more closely with blinded human judgments. MTR screens candidates for motion and texture before ranking them with WMReward. 
It achieves the highest PhysicsIQ$^\star$ scores among the evaluated methods and is the only method to outperform uniform selection for all three tested generators. Its gains over WMReward also extend to spatial and weighted spatial IoU, which are unaffected by the metric modification. Furthermore, MTR improves semantic adherence over WMReward on VideoPhy using thresholds selected on PhysicsIQ. Human raters prefer its selections, and its performance improves with larger candidate pools.
More broadly, increasing inference-time compute can amplify scoring biases. Reliable progress requires auditing both rewards and evaluation metrics for degenerate outputs that score well without demonstrating physical plausibility.

\noindent\textbf{Limitations.}
MTR relies on motion and texture statistics that may be less reliable under strong camera motion or substantial appearance changes. PhysicsIQ$^\star$ removes credit for correctly predicted stillness from ST IoU but does not address other limitations of mask-based evaluation.

\section*{Acknowledgements}
This work was supported by a startup grant from the Mohamed bin Zayed University of Artificial Intelligence (MBZUAI) under grant number 11-101-5050-62410-CMS000-BF0111-KD234-00.

\bibliography{main}

\clearpage

\clearpage
\ifcvprversion
  \setcounter{page}{1}
  \maketitlesupplementary
  \appendix
\else
  \appendix
  \section*{Supplementary Material}
  \suppressfloats[t] 
\fi

\begin{table*}[t]
  \centering
  \caption{\textbf{Generation settings on PhysicsIQ.}
  Each model generates 16 candidates per input.
  Saved frames contain only the generated continuation; evaluation resamples this continuation to 80 frames at 16 FPS.
  }
  \label{tab:generation-settings}
  \small
  \setlength{\tabcolsep}{5pt}
  \begin{tabular*}{\textwidth}{@{\extracolsep{\fill}}lccc@{}}
    \toprule
    Hyperparameter & \shortstack{Wan2.1-14B\\(I2V)} & \shortstack{CogVideoX-5B\\(I2V)} & \shortstack{MAGI-1-4.5B\\(V2V)} \\
    \midrule
    Conditioning & Text and image & Text and image & Text and video \\
    Height & 464 & 480 & 480 \\
    Width & 832 & 720 & 720 \\
    Generated frames & 81 & 49 & 120 \\
    Saved frames & 80 & 40 & 120 \\
    FPS & 16 & 8 & 24 \\
    Sampling steps & 40 & 50 & 64 per chunk \\
    CFG scale & 5.0 & 6.0 & Scheduled \\
    Flow shift & 3.0 & --- & 3.0 \\
    Sampler & UniPC & DDIM & Chunkwise Euler \\
    Dynamic CFG & No & No & Yes \\
    \bottomrule
  \end{tabular*}
\end{table*}

\section{Experimental Settings}
\label{sec:generation-settings}

\subsection{PhysicsIQ}
\label{sec:physicsiq-settings}

\Cref{tab:generation-settings} lists the generation settings for the models in \cref{tab:physicsiq-comparison}.
We use the original PhysicsIQ descriptions and conditioning inputs~\cite{motamed2025physicsiq}.
The I2V models receive the observed image and text; MAGI-1 receives the 3\,s conditioning clip and text.
Evaluation uses the 5\,s continuation, resampled to 80 frames at 16 FPS.
All other settings follow the official model and benchmark defaults.
WMReward and MTR rank videos from the same candidate pools using V-JEPA~2 ViT-giant.

\paragraph{MAGI V2V.}
We use the unquantized MAGI-1-4.5B~\cite{teng2025magi} with 64 Euler steps per chunk, flow shift 3.0, and the model's guidance schedule.
The conditioning clip is sampled at 24 FPS and resized to $720\times480$, giving 72 input frames and 18 VAE latent frames.
Five generated chunks of 24 frames form the 5\,s continuation; conditioning frames are excluded from evaluation.
Candidate $j$ for input $i$ uses seed $710000+16i+j$.
MTR uses the observed frame at the end of the conditioning clip as its texture reference.
All settings follow the official MAGI-1-4.5B and benchmark settings.

\subsection{Threshold Selection}
\label{sec:threshold-selection}

\begin{figure}[t]
  \centering
  \ifcvprversion
    \includegraphics[width=\linewidth]{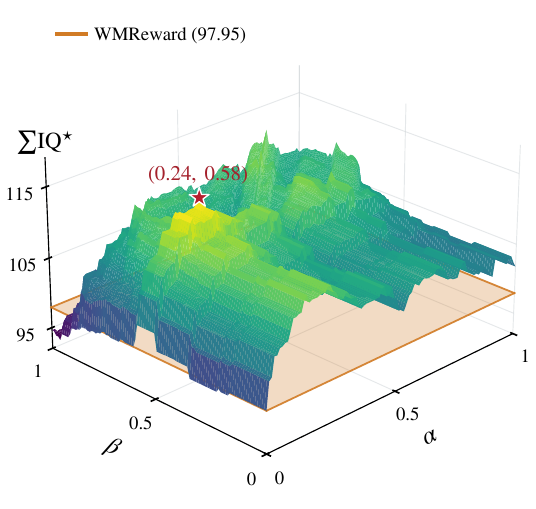}
  \else
    \includegraphics[width=0.6\linewidth]{sec/fig/PDF/parameter.pdf}
  \fi
  \caption{\textbf{Threshold selection.}
  Summed IQ$^\star$ over the four generators on the held-out subset with $N=16$ and $K=8$.
  The orange plane shows WMReward on the same inputs; the star marks $(\alpha,\beta)=(0.24,0.58)$.}
  \label{fig:threshold-selection}
\end{figure}

We select the thresholds of MTR on a held-out subset of 30 PhysicsIQ inputs, sampled without replacement from the 198 inputs with NumPy seed 45.
On this subset, we fix $N=16$ and $K=8$ and search $\alpha,\beta\in[0,1]$ in steps of 0.01 to maximize the summed IQ$^\star$ over the generators, which selects $\alpha=0.24$ and $\beta=0.58$.
All PhysicsIQ results use the remaining 168 inputs, with the normalization, baselines, and maxima recomputed on this set, and the same thresholds transfer unchanged to all 344 VideoPhy test prompts ($N=8$, $K=4$). 
\Cref{fig:threshold-selection} shows the summed IQ$^\star$ of MTR over the $(\alpha,\beta)$ grid on the same 30 inputs, with the summed IQ$^\star$ of WMReward shown as a plane.
It is clear that the selected thresholds are the maximum of summed IQ$^\star$, and that MTR outperforms WMReward on a wide range of parameters.
We can draw the conclusion that MTR is robust to threshold selection, and the selected thresholds transfer well to VideoPhy without retuning.

\subsection{VideoPhy}
\label{sec:videophy-settings}

We use the prompts in the VideoPhy test split~\cite{bansal2024videophy}: 143 describe interactions between two solids, 146 between a solid and a fluid, and 55 between two fluids.
Both Wan2.1-14B (T2V) and MAGI-1-4.5B (T2V) receive text alone.
\Cref{tab:videophy-generation-settings} gives their generation settings~\cite{wan2025wan,teng2025magi}.
Wan uses the default negative prompt, and all generated frames are retained for both models.
MAGI uses the unquantized, undistilled base checkpoint, with 64 Euler steps per chunk, flow shift 3.0, and the official guidance schedule.

\begin{table}[t]
  \centering
  \caption{\textbf{Generation settings on VideoPhy.}}
  \label{tab:videophy-generation-settings}
  \small
  \setlength{\tabcolsep}{3pt}
  \begin{tabular*}{\columnwidth}{@{\extracolsep{\fill}}lcc@{}}
    \toprule
    Hyperparameter & Wan2.1-14B & MAGI-1-4.5B \\
    \midrule
    Height & 480 & 480 \\
    Width & 832 & 720 \\
    Generated and saved frames & 81 & 120 \\
    FPS & 16 & 24 \\
    Sampling steps & 50 & 64 per chunk \\
    CFG scale & 5.0 & Scheduled \\
    Flow shift & 5.0 & 3.0 \\
    Sampler & UniPC & Chunkwise Euler \\
    Dynamic CFG & No & Yes \\
    \bottomrule
  \end{tabular*}
\end{table}

\paragraph{Generation and selection.}
Each model's pool contains eight candidates for each prompt, giving 2,752 videos per model.
Candidate $j\in\{0,\ldots,7\}$ for prompt $i\in\{0,\ldots,343\}$ uses seed $42+8i+j$.
WMReward and MTR use the same candidates and V-JEPA~2 ViT-giant backbone.
The scorer samples at most 49 frames uniformly, resizes them to $256\times256$, and uses windows of 16 frames with eight context frames and stride eight, giving five complete windows per video.
MTR uses the PhysicsIQ thresholds $\alpha=0.24$ and $\beta=0.58$ without retuning, and $K=N/2=4$.

\paragraph{Automatic evaluation.}
We use the official VideoCon-Physics evaluator from VideoPhy~\cite{bansal2024videophy}.
The evaluator receives 32 uniformly sampled frames. SA uses both the video and caption; PC uses the video alone.
We use the official templates, preprocessing, and weights, with a maximum sequence length of 256.
For each question, the score is $P(\mathrm{Yes})/[P(\mathrm{Yes})+P(\mathrm{No})]$ at the answer position.
\Cref{tab:VideoPhy,tab:Ablation} report these probabilities averaged across videos and multiplied by 100, without thresholding.

\subsection{Hardware and Time}
\paragraph{Generation time.}
\label{sec:generation-hardware}
\Cref{tab:generation-hardware} summarizes the hardware and generation time for the candidate pools evaluated in \cref{tab:physicsiq-comparison,tab:VideoPhy}.
Each PhysicsIQ pool contains 3,168 videos ($198\times16$), and each VideoPhy pool contains 2,752 videos ($344\times8$).

\begin{table}[t]
  \centering
  \caption{\textbf{Hardware and generation time.}
  Time is for the full candidate pool of each model.}
  \label{tab:generation-hardware}
  \footnotesize
  \setlength{\tabcolsep}{3pt}
  \begin{tabular*}{\columnwidth}{@{\extracolsep{\fill}}lcc@{}}
    \toprule
    Model & GPUs & Time (h) \\
    \midrule
    \multicolumn{3}{c}{PhysicsIQ} \\
    \midrule
    Wan2.1-14B (I2V) & $8\times$ A100 & 83 \\
    CogVideoX-5B (I2V) & $8\times$ A100 &  25 \\
    MAGI-1-4.5B (V2V) & $16\times$ RTX PRO 6000 & 42 \\
    \midrule
    \multicolumn{3}{c}{VideoPhy} \\
    \midrule
    Wan2.1-14B (T2V) & $8\times$ A100 & 93 \\
    MAGI-1-4.5B (T2V) & $8\times$ A100 & 71 \\
    \bottomrule
  \end{tabular*}
\end{table}

\paragraph{Reward evaluation time.}
\label{sec:reward-time}
\Cref{tab:reward-time} summarizes the total scoring time on two A100 (40\,GB) GPUs.
All methods are timed on the same video and these costs are used for all three model pools; video decoding and preprocessing are included, while model loading is excluded.
MTR screens all candidates on PhysicsIQ with $N=16$ (3,168 videos per model) and computes V-JEPA scores only for those retained with $\alpha=0.24$, $\beta=0.58$, and $K=8$.

\begin{table}[t]
  \centering
  \caption{\textbf{Total reward evaluation time on PhysicsIQ.} Times are in minutes; the last row sums all models.}
  \label{tab:reward-time}
  \footnotesize
  \setlength{\tabcolsep}{3pt}
  \begin{tabular*}{\columnwidth}{@{\extracolsep{\fill}}lccc@{}}
    \toprule
    Model & GEOPHYS & WMReward & MTR \\
    \midrule
    Wan2.1-14B (I2V) & 74.1 & 86.1 & 66.2 \\
    CogVideoX-5B (I2V) & 74.1 & 86.1 & 72.3 \\
    MAGI-1-4.5B (V2V) & 74.1 & 86.1 & 73.1 \\
    \midrule
    All models & 222.3 & 258.3 & 211.6 \\
    \bottomrule
  \end{tabular*}
\end{table}

\section{Additional PhysicsIQ Results}
\label{sec:additional-physicsiq}


\subsection{\texorpdfstring{Maximum Scores $Q_{\max}$}{Maximum Scores}}
\label{sec:physicsiq-maxima}

\Cref{tab:physicsiq-maxima} gives the maximum scores available in the candidate pools used in \cref{tab:physicsiq-comparison}.
Each component is optimized separately within each input: we maximize the IoUs and minimize MSE.
For IQ and IQ$^\star$, we select the candidate with the largest contribution to the respective composite score, using the fixed real recording.
We then aggregate the selected components and clip the final score.

\begin{table}[t]
  \centering
  \caption{\textbf{Maximum scores on PhysicsIQ.}
  Best attainable values on the 168 evaluation inputs from the pools of 16 candidates in \cref{tab:physicsiq-comparison}.
  Each metric is optimized separately; MSE is minimized.
  IQ and IQ$^\star$ maxima select candidates by their contributions to the respective dataset scores.}
  \label{tab:physicsiq-maxima}
  \footnotesize
  \setlength{\tabcolsep}{2pt}
  \begin{tabular*}{\columnwidth}{@{\extracolsep{\fill}}l*{3}{c}@{}}
    \toprule
    Metric & \shortstack{Wan2.1-14B\\(I2V)} & \shortstack{CogVideoX-5B\\(I2V)} & \shortstack{MAGI-1-4.5B\\(V2V)} \\
    \midrule
    Spatial IoU\up & 0.4626 & 0.3930 & 0.4628 \\
    ST IoU\up & 0.2458 & 0.2912 & 0.3604 \\
    ST IoU$^\star\uparrow$ & 0.0566 & 0.0525 & 0.0874 \\
    Weighted IoU\up & 0.2968 & 0.2312 & 0.3040 \\
    MSE\dn & 0.00530 & 0.00527 & 0.00446 \\
    IQ (\%)\up & 51.36 & 48.15 & 60.80 \\
    IQ$^\star$ (\%)\up & 44.20 & 38.66 & 50.45 \\
    \bottomrule
  \end{tabular*}
\end{table}

\subsection{Original ST IoU}
\label{sec:original-st-iou}

\Cref{tab:original-st-iou} reports the original ST IoU for the same selections as \cref{tab:physicsiq-comparison}.
It complements the corrected ST IoU$^\star$ in the main results, using the same baseline and BoN selections.

\begin{table}[t]
  \centering
  \caption{\textbf{Original ST IoU on PhysicsIQ.}
  Values use the same 168 evaluation inputs, mean baseline, and BoN selections as \cref{tab:physicsiq-comparison}.}
  \label{tab:original-st-iou}
  \footnotesize
  \setlength{\tabcolsep}{2pt}
  \begin{tabular*}{\columnwidth}{@{\extracolsep{\fill}}l*{3}{c}@{}}
    \toprule
    Selection & \shortstack{Wan2.1-14B\\(I2V)} & \shortstack{CogVideoX-5B\\(I2V)} & \shortstack{MAGI-1-4.5B\\(V2V)} \\
    \midrule
    Baseline & 0.1058 & 0.1399 & 0.2381 \\
    VideoMAE (BoN) & 0.0861 & 0.1056 & 0.1978 \\
    Qwen3-VL (BoN) & 0.1164 & 0.1747 & 0.2704 \\
    GEOPHYS (BoN) & 0.1617 & 0.2274 & 0.3009 \\
    WMReward (BoN) & 0.1709 & 0.2173 & 0.3031 \\
    MTR (BoN) & 0.1574 & 0.2014 & 0.2964 \\
    \bottomrule
  \end{tabular*}
\end{table}

\begin{figure*}[t]
  \centering  \includegraphics[width=0.9\textwidth]{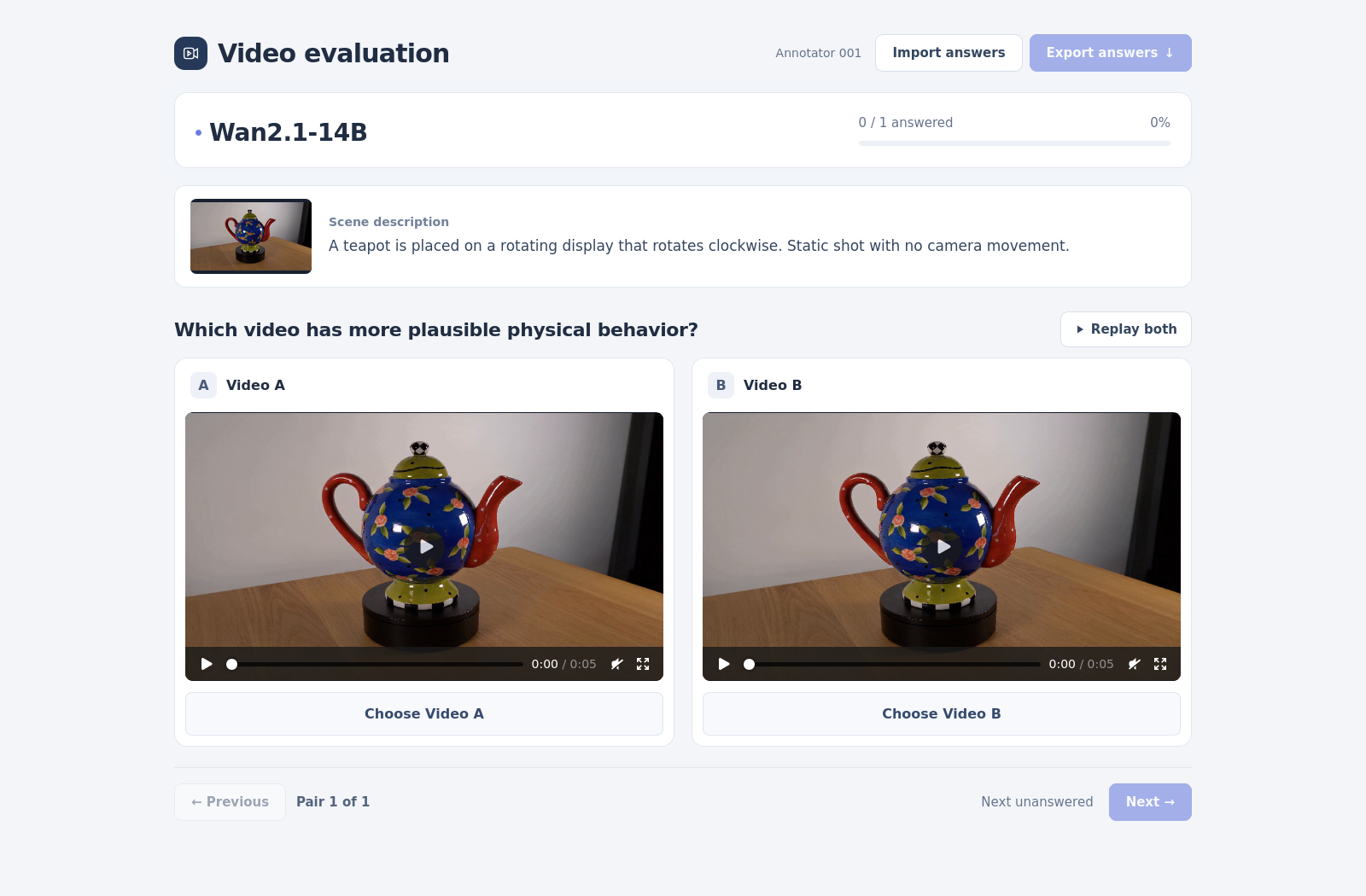}
  \caption{\textbf{Blind human evaluation interface.}
  Annotators see the generator, scene description, conditioning frame, and two completed videos for the same input.
  They choose A or B according to physical plausibility. Method names and automatic scores are hidden.
  }
  \label{fig:human-interface}
\end{figure*}

\subsection{Additional Generator: Wan2.2}
\label{sec:wan22-physicsiq}

\Cref{tab:wan22-physicsiq} evaluates Wan2.2-14B (I2V) on the same 168 PhysicsIQ inputs as \cref{tab:physicsiq-comparison}, with $N=16$ candidates per input.
MTR uses the same thresholds $\alpha=0.24$, $\beta=0.58$, and $K=8$.
Normalization, the mean baseline, and maxima are recomputed on these inputs; the IQ and IQ$^\star$ maxima are 55.24 and 48.45, respectively.
On Wan2.2, MTR achieves the highest IQ$^\star$ (35.36 \vs 33.47 for WMReward) and IQ$^\star_{\mathrm{FMG}}$ (15.80\% \vs 3.59\%), along with the highest spatial IoU and ST IoU$^\star$.
WMReward is slightly better on the original IQ (42.13 \vs 42.09), weighted IoU, and MSE, so the two rewards are nearly tied under the original metric, whereas MTR leads under the corrected one.

\section{Blind Human Evaluation}
\label{sec:human-protocol}

The human study serves two purposes: validating PhysicsIQ$^\star$ independently of any selection method, and comparing MTR with WMReward through blind A/B judgments.
\Cref{fig:human-interface} shows the interface\ifcvprversion; its code and the analysis scripts are included in the supplementary material\fi.

\begin{table}[t]
  \centering
  \caption{\textbf{Blind human evaluation.}
  $P$ is the number of randomly sampled video pairs per generator; the IQ and IQ$^\star$ columns report agreement with human preferences on these pairs.
  WMReward and MTR columns report human win rates on the pairs of videos selected by the two methods.
  }
  \label{tab:Human-evaluation}
  \footnotesize
  \setlength{\tabcolsep}{2pt}
  \begin{tabular*}{\columnwidth}{@{\extracolsep{\fill}}lrrrrr@{}}
    \toprule
    Model & $P$ & \shortstack{IQ\\(\%)} & \shortstack{IQ$^\star$\\(\%)}
    & \shortstack{WMReward\\(\%)} & \shortstack{MTR\\(\%)} \\
    \midrule
    \multicolumn{6}{c}{PhysicsIQ} \\
    \midrule
    Wan2.1-14B (I2V) & 594 & 58.92 & 67.00 & 42.09 & 57.91 \\
    CogVideoX-5B (I2V) & 594 & 54.71 & 61.45 & 44.44 & 55.56 \\
    MAGI-1-4.5B (V2V) & 594 & 56.06 & 63.97 & 45.96 & 54.04 \\
    \midrule
    \multicolumn{6}{c}{VideoPhy} \\
    \midrule
    Wan2.1-14B (T2V) & 1032 & --- & --- & 43.12 & 56.88 \\
    MAGI-1-4.5B (T2V) & 1032 & --- & --- & 44.00 & 56.00 \\
    \bottomrule
  \end{tabular*}
\end{table}

\begin{table*}[t]
  \centering
  \caption{\textbf{Generation performance of Wan2.2-14B (I2V) on PhysicsIQ.}
  BoN with $N=16$ on the 168 evaluation inputs.
  The model row averages all 16 candidates per input; FMG uses this baseline and the maxima on the same inputs, following \cref{tab:physicsiq-comparison}.
  Best and second-best values are bold and underlined, respectively.}
  \label{tab:wan22-physicsiq}
  \footnotesize
  \setlength{\tabcolsep}{3pt}
  \begin{tabular*}{\textwidth}{@{\extracolsep{\fill}}l*{8}{c}@{}}
    \toprule
    Model and selection
    & \shortstack{Spatial IoU\up}
    & \shortstack{ST IoU$^\star$\up}
    & \shortstack{Weighted IoU\up}
    & MSE\dn
    & \shortstack{IQ (\%)\up}
    & \shortstack{IQ$^\star$ (\%)\up}
    & \shortstack{IQ$_{\mathrm{FMG}}$ (\%)\up}
    & \shortstack{IQ$_{\mathrm{FMG}}^\star$ (\%)\up} \\
    \midrule
    \textit{Wan2.2-14B} & 0.3465 & \underline{0.0401} & 0.2027 & 0.00855 & 35.72 & 32.91 & 0.00 & 0.00 \\
    \quad + VideoMAE & 0.3075 & 0.0376 & 0.1756 & 0.01145 & 31.39 & 28.83 & -22.18 & -26.25 \\
    \quad + Qwen3-VL & 0.3424 & 0.0369 & 0.2051 & 0.00895 & 37.06 & 32.43 & 6.87 & -3.08 \\
    \quad + GEOPHYS & \underline{0.3531} & 0.0338 & 0.2214 & 0.00812 & 41.19 & \underline{33.61} & 28.06 & \underline{4.51} \\
    \quad + WMReward & 0.3410 & 0.0355 & \textbf{0.2250} & \textbf{0.00756} & \textbf{42.13} & 33.47 & \textbf{32.87} & 3.59 \\
    \quad + MTR & \textbf{0.3660} & \textbf{0.0419} & \underline{0.2240} & \underline{0.00806} & \underline{42.09} & \textbf{35.36} & \underline{32.65} & \textbf{15.80} \\
    \bottomrule
  \end{tabular*}
\end{table*}

\paragraph{Sampling and presentation.}
For PhysicsIQ, we sample three completed videos uniformly from each pool of 16, independently of scores and method selections, and evaluate all three pairs for each of the 198 inputs, yielding 594 pairs per generator.
For VideoPhy, three videos from each pool of eight give 1032 pairs across 344 prompts per generator.
In addition, each input contributes the pair of videos selected by WMReward and MTR, unless both methods select the same video; a pair that coincides with a sampled pair is shown once.
Pair order and A/B positions are randomized independently for each annotator.
The page shows the generator, prompt, and available conditioning image or video, while hiding method names and scores.
Annotators choose the video with more plausible physical behavior.

\paragraph{Analysis.}
Three annotators judge every pair, and the majority of their A/B choices determines the human preference.
On PhysicsIQ, IQ and IQ$^\star$ rank the same video pairs: we normalize each video's components by the dataset means of the real recordings (\cref{eq:dataset-means}) and omit the final clipping to avoid ties.
Agreement counts as 1 for a matching preference, 0 for the opposite preference, and 0.5 for equal scores.
The WMReward and MTR columns report human win rates on the pairs of selected videos.
PhysicsIQ rates are averaged within each physical scene and then across scenes.

\paragraph{Ethics and consent.}
The study recorded only anonymous A/B choices on generated videos; the annotation pages collect no personal information about the annotators.
Because it involved no personal data and only minimal risk, the study was not submitted for IRB review.
Annotators took part voluntarily and agreed to the use of their anonymous judgments in this work.

\paragraph{Results.}
As shown in \cref{tab:Human-evaluation}, IQ$^\star$ agrees with human preferences more often than IQ for all three PhysicsIQ generators (61.45--67.00\% \vs 54.71--58.92\%), supporting the removal of credit for empty motion masks. 
Human raters also prefer the selections of MTR over those of WMReward for all three PhysicsIQ generators, with win rates of 57.91\% on Wan2.1, 55.56\% on CogVideoX, and 54.04\% on MAGI-1, and for both VideoPhy generators, with 56.88\% on Wan2.1 and 56.00\% on MAGI-1.

\section{Additional Qualitative Results}
\label{sec:more-visualization}
\begin{figure*}[t]
  \centering
  \includegraphics[width=\textwidth]{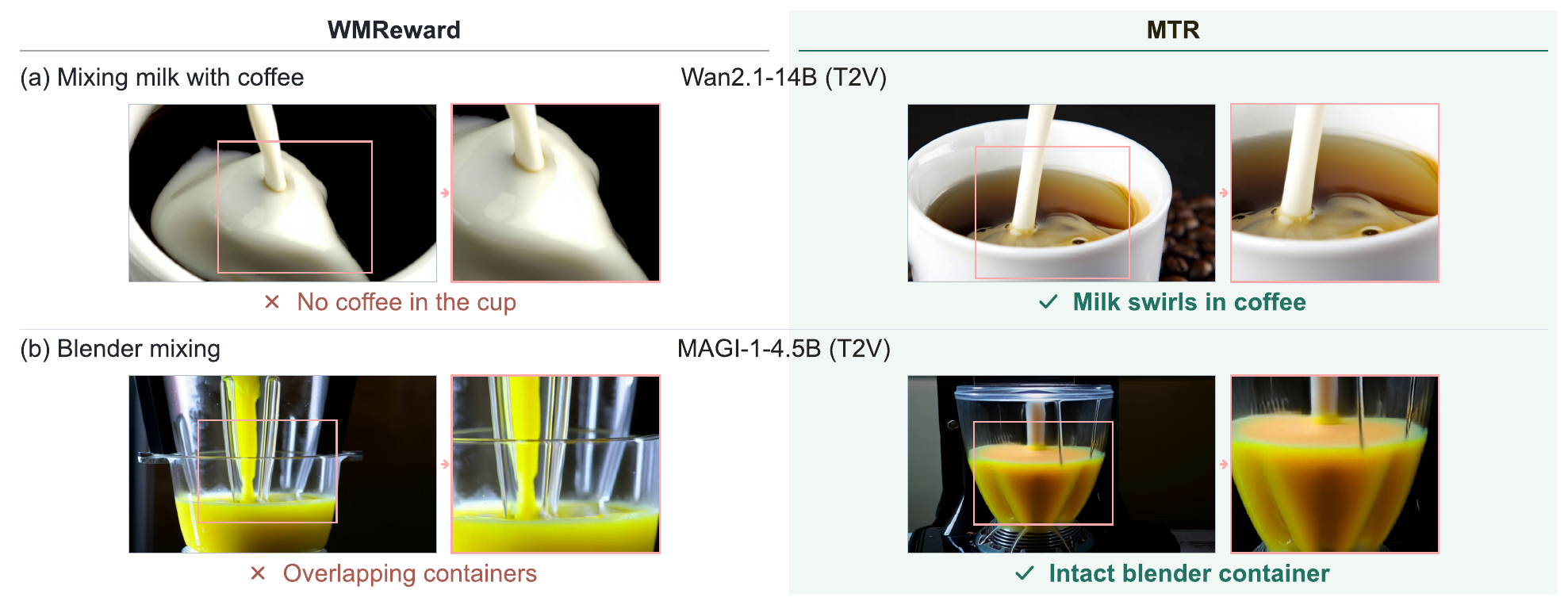}
  \caption{\textbf{Videos selected by MTR and WMReward on VideoPhy.}
  (a) Mixing milk with coffee with Wan2.1 (T2V) and (b) blender mixing with MAGI-1 (T2V), with WMReward on the left and MTR on the right.
  Boxes mark the enlarged regions.
  WMReward selects videos with no coffee in the cup and with overlapping containers.
  MTR selects videos in which the milk swirls in the coffee and the blender container stays intact.}
  \label{fig:selection-videophy}
\end{figure*}

\Cref{fig:selection-videophy} compares videos selected by MTR and WMReward on VideoPhy.
Both methods select from the same candidate pool for each input, and frames are shown at matching times.

\end{document}